\documentclass[lettersize,journal]{IEEEtran}
\usepackage[utf8]{inputenc}
\usepackage[T1]{fontenc}
\usepackage{lmodern}
\usepackage{amsmath,amsfonts}
\DeclareMathOperator{\avg}{avg}
\DeclareMathOperator{\std}{std} 
\usepackage{algorithmic}
\usepackage{algorithm}
\usepackage{array}
\usepackage[caption=false,font=normalsize,labelfont=sf,textfont=sf]{subfig}
\usepackage{textcomp}
\usepackage{stfloats}
\usepackage{url}
\usepackage{verbatim}
\usepackage{graphicx}
\usepackage{cite}
\usepackage{booktabs}
\usepackage[pagebackref,breaklinks,colorlinks]{hyperref}
\usepackage{cleveref}

\usepackage{xcolor}         

\usepackage[normalem]{ulem} 

\newcommand{\meanq}{\(\overline{Q}\)}

\begin{document}

\title{Fused Geospatial Embeddings for Compact Neural Representations:\\ A Winning Solution to the \textit{Embed2Scale} Challenge}

\author{Dávid Kerekes, Eric Brune, Ritu Yadav, Rikard Vinge, Isabelle Wittmann,\\ Valerio Marsocci, Yuru Jia, Conrad M.\ Albrecht, Andrea Nascetti
\thanks{Dávid Kerekes, Ritu Yadav, Yuru Jia, and Andrea Nascetti are with KTH Royal Institute of Technology.}
\thanks{Eric Brune is with Kuva Space and KTH Royal Institute of Technology.}%
\thanks{Isabelle Wittmann is with the EcoVision Lab, University of Zurich.}%
\thanks{Rikard Vinge is with the Deutsches Zentrum für Luft- und Raumfahrt e.V.\ (DLR). Conrad M.\ Albrecht is currently with the University of Oxford. Part of his contribution was made while he was with DLR.}%
\thanks{Valerio Marsocci is with ESA $\phi$-Lab.}%
}

\markboth{IEEE Transactions on Geoscience and Remote Sensing}%
{Kerekes \MakeLowercase{\textit{et al.}}: Fused Geospatial Embeddings for Compact Neural Representations}

\maketitle

\begin{abstract}
We present the neural compression approach that won the Embed2Scale data challenge at CVPR 2025. Utilizing a set of foundation models (FMs), our method compresses multiseasonal, multimodal Sentinel-1 (radar) and Sentinel-2 (optical) data cubes into a 1024-dimensional vector, achieving an overall compression ratio of 7351:1. A simple autoencoder with a two-layer encoder fuses the embeddings of five pretrained geospatial FMs (CROMA, DOFA, Scale-MAE, Copernicus-FM, and Prithvi-EO-2.0). With the aid of NeuCo-Bench we demonstrate that our approach outperforms each individual FM. Fusing all embeddings performs on par with or better than fusing any subset, which makes fusion a robust strategy when neither the downstream tasks nor the relative performance of the FMs is known a priori. Our attribution analysis verifies that NeuCo-Bench's linear probes rely on different FMs for different downstream tasks. We also study the interplay between the reconstruction error and the NeuCo-Bench score. To stabilize this score, we suggest increasing the number of labeled samples per downstream task, and using regularized and zero-initialized linear probes. Our code is available at \url{https://github.com/KerekesDavid/embed2scale-solution}.
\end{abstract}


\section{Introduction}

\IEEEPARstart{D}{ata} compression is critical for retrieving, storing, and processing an ever-increasing amount of Earth Observation (EO) data. EO-specific compression can lower storage and processing costs, thereby reducing environmental impact, and can accelerate research workflows and democratize access to remote sensing data \cite{Gomes_2025}.
Recent advances in artificial intelligence (AI) for remote sensing \cite{janga2023review} open avenues for representing EO data beyond raw pixel (two-dimensional) or voxel (three-dimensional) information. Neural embeddings distill spectral, spatial, and temporal information into compact vectors for downstream tasks, bridging data compression with representation learning.

In EO, efforts in neural data compression focus on compact and generalizable representations such as MOSAIKS~\cite{Rolf_2021} and recent geospatial foundation model (FM) embeddings such as AlphaEarth~\cite{brown2025alphaearthfoundationsembeddingfield}. MOSAIKS constructs fixed feature embeddings that enable efficient linear modeling across tasks, emphasizing accessibility and minimal training requirements. In contrast, the closed-source AlphaEarth model learns globally consistent, 64-dimensional embeddings from multimodal data, which are distributed as analysis-ready features for a wide range of downstream applications.

Computer vision has explored compression at several levels of representation: latent embeddings that preserve semantic and generative utility, such as REGEN for video~\cite{zhang2025regen}, and token-level compression, which prunes or merges redundant tokens in vision transformers~\cite{bolya2023token, chen2023diffrate}. Model compression through pruning, quantization, and distillation~\cite{li2023model}, in contrast, reduces the size of the networks rather than of the data.

\begin{table}[t]
    \centering
    \caption{\meanq{} scores of the Embed2Scale challenge top performers, as reported in the challenge results \cite{embed2scale_evalai2025, embed2scale_supplement2025}. $\overline{Q}_{fix}$ is the leaderboard score of our method, retrained with corrected embeddings and the inverse-variance loss weights (\cref{sec:embedding_correction}). It corresponds to the ``All'' row in \cref{tab:ablation_results}, under the default NeuCo-Bench evaluation settings.}
    \label{tab:challenge_results}
        \begin{tabular}{@{}lccc@{}}
        \toprule
        Team                    & \meanq{} & & $\overline{Q}_{fix}$ \\ \midrule
        \textbf{KTH And Friends (ours)}  & \textbf{15.23} & $\rightarrow$ & \textbf{16.70} \\
        404 Embedding Not Found          & 14.87 & & \\
        TeamGrelous                      & 13.03 & & \\
        AI4G Intern Squad                & 12.80 & & \\
        ... & & &  \\
        Mean Baseline                    & -0.79 & & \\ \bottomrule
        \end{tabular}
\end{table}

Embeddings typically summarize a wide variety of information from multiple sensors over a period of time for a given geo-location. Yet neural compression with FMs is underexplored in the literature, particularly without explicit EO image reconstruction. The \textit{Embed2Scale} data compression challenge~\cite{grssieeeEARTHVISION2025} at the 2025 CVPR EarthVision workshop addressed this setting. Its evaluation is now available as NeuCo-Bench~\cite{vinge2025neucobenchnovelbenchmarkframework,Wittmann_NeuCo-Bench_2025}, an open-source community framework that grew out of the data challenge~\cite{embed2scale_evalai2025,embed2scale_supplement2025}. Instead of assessing reconstruction fidelity, NeuCo-Bench measures how much task-relevant information an embedding retains: it evaluates embeddings by linear probing on diverse downstream EO tasks, independently of the underlying encoder. During the challenge, these tasks were undisclosed to the participants.

In the \emph{embedding-only} framework provided by NeuCo-Bench, a four-season, multimodal, multispectral Sentinel-1/2 data cube is compressed into a single 1024-dimensional embedding vector. Without further fine-tuning, linear probes on these embeddings serve the following downstream tasks: prediction of \textbf{biomass} in a scene, \textbf{crop} and \textbf{land cover} fraction estimates, regression of the percentage of \textbf{cloud} cover, the estimation of statistics of summer surface \textbf{temperature}, and the fraction of pixels \textbf{missing data}. Two auxiliary tasks serve as sanity checks and prevent challenge participants from inferring the specifics of the downstream applications: classification and regression of random noise (but see \cref{sec:noise_tasks}). In this way, the challenge encouraged the generated embeddings to stay broadly informative.

In this paper we present a neural compression method, based on existing FMs, that we developed for this challenge. Its design was guided by the goal of the challenge: to produce compact, reusable, and task-ready EO embeddings capable of generalizing to \emph{unknown} downstream tasks. Our approach directly learns a compact, fused representation from multiple FM embeddings via a lightweight autoencoder. It leverages the representational diversity of a curated ensemble of five FMs: Copernicus-FM~\cite{wang2025unifiedcopernicusfoundationmodel}, CROMA~\cite{fuller2023cromaremotesensingrepresentations}, DOFA~\cite{xiong2024neuralplasticityinspiredmultimodalfoundation}, Prithvi-EO-2.0~\cite{szwarcman2025prithvieo20versatilemultitemporalfoundation}, and Scale-MAE~\cite{reed2023scalemaescaleawaremaskedautoencoder}. The resulting embedding summarizes all four seasons and both sensors of a location in a single vector and is usable under limited computational budgets. This design explicitly promotes practical deployment in low-resource or large-scale settings.

Our submission ranked first in the challenge based on absolute performance (see \cref{tab:challenge_results}), and scored second behind Xu et al.~\cite{xu2025geospatialfoundationalembeddertop1,embed2scale_supplement2025} in an alternative scoring scheme where task weights were adjusted to reflect difficulty based on other competitors' results. We demonstrate that merging these diverse FM features outperforms each individual FM, and that fusions without the strongest FM still outperform each of their members. When neither the downstream tasks nor the relative performance of the FMs is known a priori, fusion is a robust strategy.

We present and evaluate the challenge-winning architecture without any conceptual modifications, to avoid overfitting it to the benchmark tasks. We do, however, fix an error in the evaluation tasks and one in the generation of our embeddings: the random tasks were correlated with the data, and two of our FMs used random initializations instead of pretrained weights (see \cref{sec:noise_tasks,sec:embedding_correction}).

To explore our neural compression method beyond the challenge result, we ask three questions, and answer each with one analysis:
\begin{itemize}
    \item \textit{Does fusing multiple FMs consistently beat single FMs under a high compression ratio?} An ablation study over subsets of the five FMs measures how much each model adds to the downstream scores.
    \item \textit{Which FMs are used for predictions, and for which tasks?} An attribution analysis of the NeuCo-Bench linear probes traces their predictions back to the FM embeddings, and shows which FMs the probes rely on for each task.
    \item \textit{Does the reconstruction error predict performance on downstream tasks?} An analysis of the training dynamics of the compression autoencoder compares its reconstruction error to the downstream scores.
\end{itemize}

\section{Data}
\label{sec:data}

\begin{figure}[tb]
    \centering
    \includegraphics[width=0.95\linewidth]{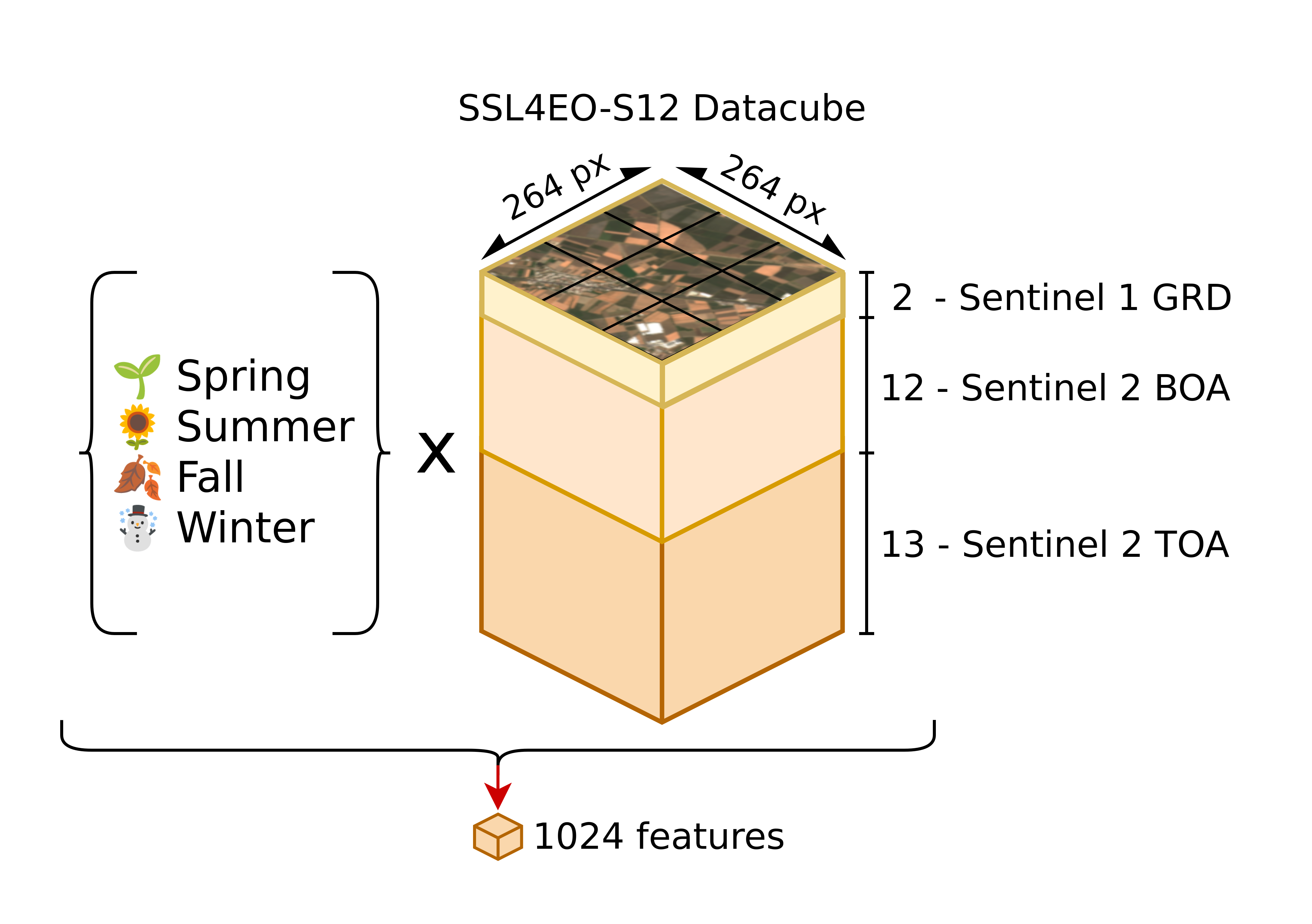}
    \caption{An SSL4EO-S12 data cube used in the challenge, and an illustration of the required compression ratio of 7351:1. Four time steps of Sentinel-1 and Sentinel-2 data are compressed into a single 1024-dimensional embedding.}
    \label{fig:datacube}
\end{figure}

\begin{figure*}[t]
    \centering
    \includegraphics[width=0.99\textwidth]{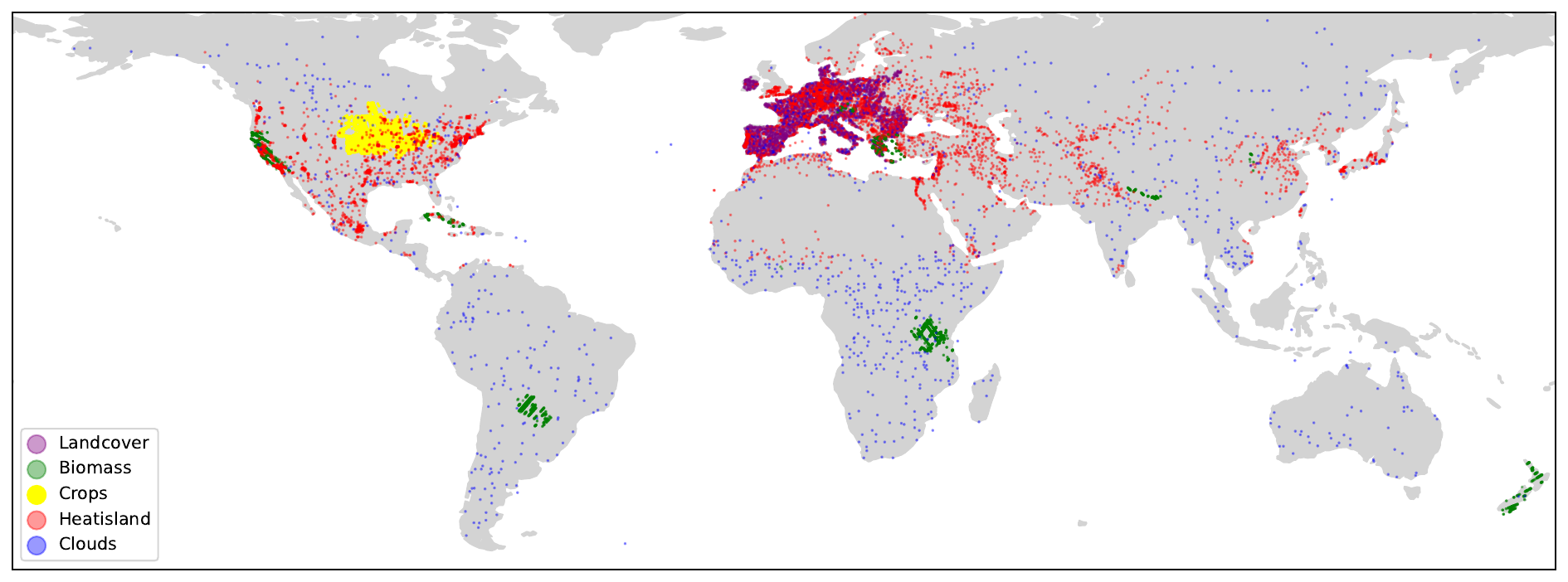}
    \caption{The distribution of samples in 
    SSL4EO-S12-downstream, 
    broken down by tasks. Source: \cite{vinge2025neucobenchnovelbenchmarkframework}.}
    \label{fig:data_distribution}
\end{figure*}
\subsection{SSL4EO-S12-downstream}
We base our experiments on the SSL4EO-S12-downstream \cite{vinge2025neucobenchnovelbenchmarkframework,huggingfaceEmbed2scaleSSL4EOS12downstreamDatasets} dataset, an openly available multimodal and multiseasonal EO dataset introduced alongside the NeuCo-Bench framework and used in the Embed2Scale challenge. The dataset follows the structure of SSL4EO-S12 v1.1~\cite{blumenstiel2025ssl4eos12v11multimodalmultiseasonal}, providing harmonized Sentinel-1 (radar) and Sentinel-2 (multispectral) observations across four seasonal time steps per location (\cref{fig:datacube}). Each sample corresponds to a geolocation and consists of a data cube of size $(4 \times 27 \times 264 \times 264)$, for 4 seasonal observations, 27 input channels, and $264 \times 264$ spatial pixels. The 27 channels include 2 Sentinel-1 GRD SAR bands (VV, VH), 13 Sentinel-2 Level-1C (L1C, top-of-the-atmosphere, TOA) bands, and 12 Sentinel-2 Level-2A (L2A, atmospherically corrected, BOA) bands. All scenes are co-registered and temporally aligned, with one observation per annual season attributed to \textit{spring}, \textit{summer}, \textit{fall}, and \textit{winter} of the northern hemisphere.

The output embeddings are 1024-dimensional vectors; the compression ratio between input and output is therefore: \[\text{CR} = \frac{4 \times 27 \times 264 \times 264}{1024} = 7350.75\]

Apart from \texttt{nodata}, the downstream tasks contain between 1,140 and 4,691 globally distributed samples across the \texttt{dev} and \texttt{eval} sets (\cref{fig:data_distribution}), based on preprocessed, geospatially non-overlapping image patches. Further dataset details are provided by Vinge et al.~\cite{vinge2025neucobenchnovelbenchmarkframework}.
The \texttt{crops} task focuses on agriculture in the U.S.\ Corn Belt, using the fraction of corn and soybean per patch as labels. The \texttt{landcover\_agriculture} and \texttt{landcover\_forest} tasks rely on European Environment Agency land cover data (2022), using the percentage of agricultural and of forest land cover per patch as labels.
The \texttt{biomass\_mean} and \texttt{biomass\_std} tasks use GEDI (a spaceborne LiDAR mounted on the International Space Station) Level 4A above-ground biomass estimates aggregated per patch. The \texttt{clouds\_reg} task predicts cloud fractions from \textit{CloudSen12+} labels \cite{aybar2024cloudsen12+}.
The \texttt{heatisland\_mean} and \texttt{heatisland\_std} tasks employ the Landsat-8 thermal infrared sensor to aggregate land surface temperature data over urban areas. Finally, the \texttt{nodata} task predicts the fraction of invalid pixels in Sentinel-2 imagery across all 13,260 downstream task samples.
The Embed2Scale challenge was split into two phases, using two separate subsets of SSL4EO-S12-downstream: an initial exploration phase, using the \texttt{dev} subset, and a short evaluation phase with limited submissions using the \texttt{eval} subset.

For the Embed2Scale challenge submission, we trained on the \texttt{eval} subset of SSL4EO-S12-downstream, and used the \texttt{dev} subset as our evaluation set (both without labels or knowledge of the downstream tasks) to measure reconstruction error and to determine the best model checkpoint to submit. The results were then computed by the challenge organizers using the labels for the \texttt{eval} set. For this paper, we switch to training on the 5,149 data cubes of the \texttt{dev} set, and evaluating both reconstruction error and downstream task performance on the 8,111 data cubes of the \texttt{eval} set, our validation set. Therefore, the linear probes only see the labeled samples from the \texttt{eval} set: 1,140 for \texttt{clouds\_reg}, 1,269 for each biomass task, 1,659 for each heat island task, 1,685 for \texttt{crops}, 2,358 for each land cover task, and 8,111 for \texttt{nodata}. The best checkpoints are selected using the lowest reconstruction error on the \texttt{eval} set, but without measuring downstream task performance on the \texttt{eval} set. However, some hyperparameters such as learning rate and number of epochs were optimized for \meanq{} on the \texttt{dev} set during the challenge.

\subsection{Replacement of the random tasks}
\label{sec:noise_tasks}
The two auxiliary tasks \texttt{random\_cls} and \texttt{random\_reg} are defined on the same 1,140 samples as \texttt{clouds\_reg}, and their labels are derived from the cloud labels: \texttt{random\_reg} equals $\texttt{clouds\_reg} \times 100$ on 264 of these samples and is zero on the remaining 876, and \texttt{random\_cls} is 1 exactly for the 260 samples on which \texttt{random\_reg} exceeds 10. Over all 1,140 samples, \texttt{random\_reg} therefore correlates with \texttt{clouds\_reg} ($r = 0.38$) and with \texttt{random\_cls} ($r = 0.93$). We exclude both tasks from all measurements and figures throughout the paper.

To replace the flawed random reference tasks, we add two tasks whose labels are drawn independently of the data, using the same 1,140 samples: \texttt{noise\_reg} with standard normal labels and \texttt{noise\_cls} with balanced binary labels. They are evaluated like the other tasks, and serve as noise baselines in \cref{fig:task_correlation,fig:attribution}, but are excluded from the reported \meanq{}, $\overline{R^2}$ and $Z_m$. As expected, the probes cannot predict \texttt{noise\_reg}: its cross-validated $R^2$ is negative for every configuration in \cref{tab:ablation_results}, and for \texttt{noise\_cls}, the F1 score stays at about 0.66, the score for always predicting true on a balanced binary task.

\section{Methodology}

\begin{figure}
    \centering
    \includegraphics[width=0.95\linewidth]{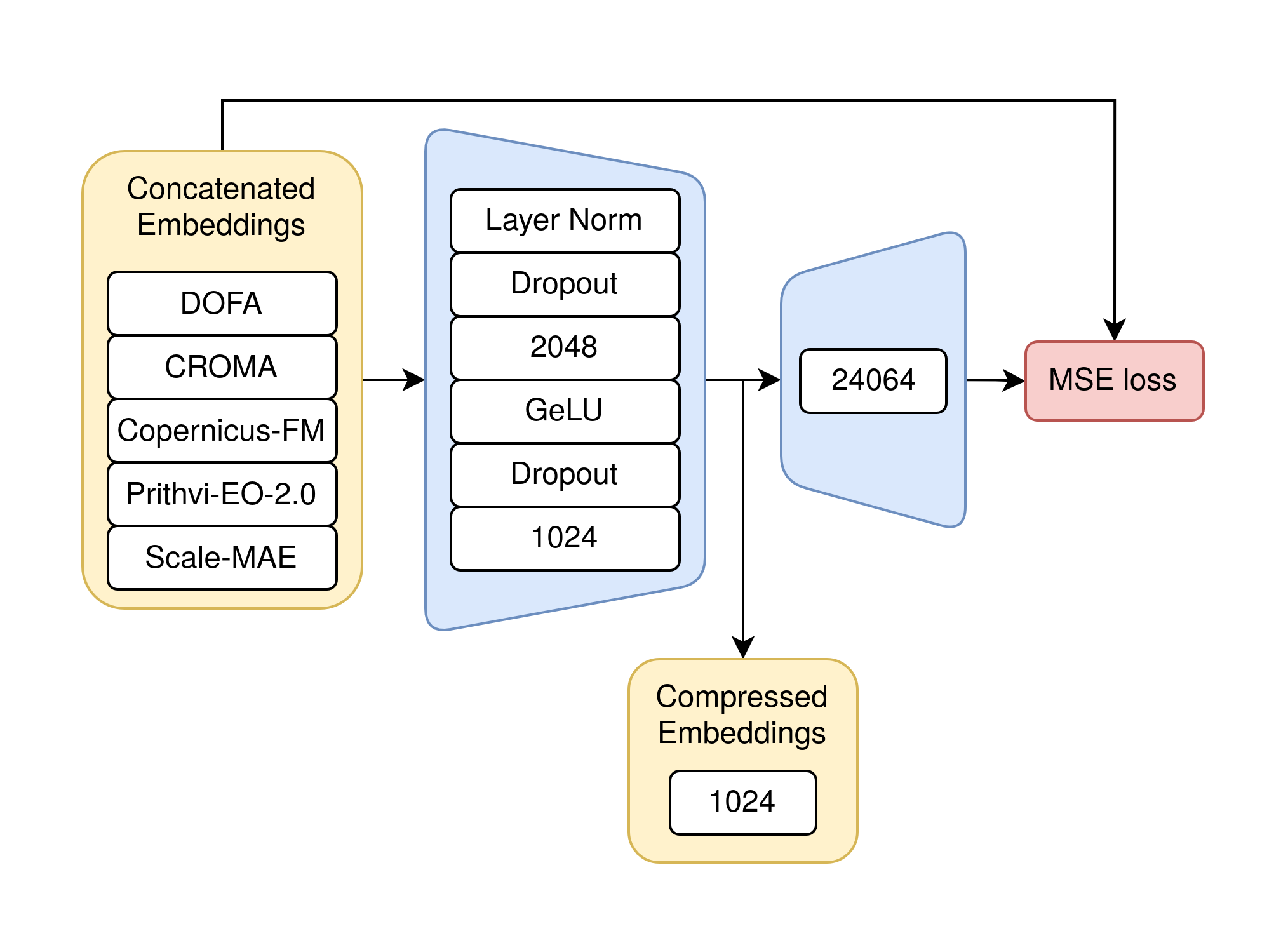}
    \caption{Overview of the proposed compression pipeline. Input images are first processed by multiple frozen geospatial FMs to extract a set of embeddings. These are then fused and compressed into a single 1024-dimensional latent vector using a lightweight autoencoder. The final embedding serves as a compact representation of the full multiseasonal input data cube.}
    \label{fig:method_flowchart}
\end{figure}

Our method compresses the embeddings of several frozen geospatial FMs into a single vector with a lightweight autoencoder (\cref{fig:method_flowchart}). We first motivate this design, then describe the FMs, the autoencoder and its training, the correction of two FM embeddings after the challenge, and the evaluation metrics.

\subsection{Design Rationale}
\label{sec:design}
FM embeddings are not guaranteed to be efficient compressions: for classic tasks such as semantic segmentation, decoders combine spatial features from multiple depths of the encoder, which together are usually larger than the input images themselves. Directly compressing the input images or hand-engineered features could therefore have performed as well as compressing the embeddings.

During the challenge, we went through multiple iterations of architectures. An early submission that simply concatenated DOFA embeddings of the Sentinel-1/2 imagery already scored high, which cemented the idea that geospatial FMs were a promising avenue to explore. In informal comparisons, compressing the image itself with a combination of engineered features and PCA performed worse than using engineered features on FM embeddings. Replacing the PCA with a convolutional autoencoder performed even better, but the best performance was achieved by the simple fully connected autoencoder presented in \cref{fig:method_flowchart}.

\subsection{Foundation Models}
\label{sec:fms}
Our method, depicted in \cref{fig:method_flowchart}, leverages embeddings from five openly available FMs\footnote{Since the conclusion of the Embed2Scale data challenge, rapid advancement of geospatial FMs has increased the options to include more state-of-the-art models such as TerraMind \cite{jakubik2025terramind} and Tessera \cite{feng2026tessera}.}, selected based on their performance in the PANGAEA benchmark~\cite{marsocci2025pangaeaglobalinclusivebenchmark}. The goal of the selection process was to cover all the plausible downstream tasks made possible by the information contained in Sentinel-1/2 bands:

\textbf{Copernicus-FM}
\cite{wang2025unifiedcopernicusfoundationmodel} targets a single encoder for both spectral and non-spectral Copernicus data. It is pretrained with masked image modeling and a light distillation term on about 18.7M aligned Sentinel-1, Sentinel-2, Sentinel-3, and Sentinel-5P samples. Hypernetworks generate its patch-embedding weights on the fly, for spectral inputs from each band's wavelength and bandwidth. We use the Base checkpoint of its vision transformer (ViT-Base) on the 15 Sentinel-1 and Sentinel-2 L1C channels of each season.

\textbf{CROMA}
\cite{fuller2023cromaremotesensingrepresentations} combines contrastive and reconstruction objectives on aligned Sentinel-1 (radar) and Sentinel-2 (optical) data. It encodes the two modalities with dedicated networks, and fuses them with a lightweight encoder into joint multimodal embeddings. We use its ViT-Large checkpoint on the Sentinel-1 and Sentinel-2 L2A bands of each season, and take the joint multimodal embedding.

\textbf{DOFA}
\cite{xiong2024neuralplasticityinspiredmultimodalfoundation} is a wavelength-conditioned, multimodal EO FM conceptually very close to Copernicus-FM. It is pretrained with masked image modeling and a small distillation loss on imagery from multiple sensors. A hypernetwork predicts patch-embedding weights from each channel's central wavelength, letting one transformer process inputs with arbitrary band counts across sensors. We use its ViT-Base checkpoint separately on the Sentinel-1 and on the Sentinel-2 L1C bands of each season.

\textbf{Prithvi-EO-2.0}
\cite{szwarcman2025prithvieo20versatilemultitemporalfoundation} is pretrained as a masked autoencoder (MAE) on global time series from NASA's Harmonized Landsat and Sentinel-2 archive. Its ViT uses three-dimensional patch and positional embeddings to handle spatiotemporal inputs natively. We use its 600M-parameter checkpoint on the six Sentinel-2 L1C bands that correspond to its Harmonized Landsat and Sentinel-2 inputs, with the four seasons as input frames.

\textbf{Scale-MAE}
\cite{reed2023scalemaescaleawaremaskedautoencoder} is pretrained as an MAE on RGB satellite imagery. It addresses multiscale imagery by conditioning the ViT positional encoding on the ground sampling distance, so that the encoding reflects the area an image covers on the ground rather than its pixel resolution. The model reconstructs low- and high-frequency versions of the masked input to obtain more robust multiscale representations. Since it takes three-channel inputs, we use its ViT-Large checkpoint separately on a Sentinel-1 and on a Sentinel-2 L1C false-color image of each season.

We reduce the output tokens of each FM to a single vector, following the model authors' recommendations where they exist: the class token for Copernicus-FM, and the average of the patch tokens for CROMA, DOFA, and Scale-MAE. Prithvi-EO-2.0 has no recommendation, so we use the mean and standard deviation over its output tokens. For networks that do not take multitemporal inputs, we compute an embedding separately for each time step, and concatenate the embeddings over the four time steps.

We do not employ any data augmentation (such as rotations, color shifts, masks, etc.) on the SSL4EO data cubes other than normalization. The FMs are frozen during the entirety of the training, allowing us to generate the FM embeddings asynchronously. This way the computational costs associated with running these large transformer models are one-time and inference only. In addition, the memory requirements for the whole pipeline are also reduced to the inference requirements of the largest FM. In our case, this means that the whole pipeline can be executed on a single consumer-grade NVIDIA GeForce RTX 3080 GPU with 10\,GiB of memory.

\subsection{Fusion Autoencoder and Training}
\label{sec:training}
We first normalize the concatenated FM embeddings as one vector with layer normalization \cite{ba2016layernormalization}. A two-layer fully connected encoder with a GELU \cite{hendrycks2023gaussianerrorlinearunits} nonlinearity then maps these 24{,}064 values to a hidden layer of 2{,}048 units, and from there to the 1024-dimensional embedding. Both layers use dropout with probability \(p = 0.1\) for regularization.
We train our encoder jointly with a single-layer linear decoder, which is intended to simulate the linear probing used in the NeuCo-Bench evaluation. In addition, work on masked autoencoders demonstrates that limiting decoder capacity encourages the encoder to learn more informative and transferable representations~\cite{he2021mae}.

We train for 160 epochs with an AdamW optimizer, a batch size of 32, a learning rate of $10^{-4}$, and a weight decay of 0.05. We employ learning rate scheduling, dividing the learning rate by 10 after epoch 95, and again after epoch 143.

The loss function is the per-FM weighted sum of the mean squared error (MSE) of the reconstructed FM embeddings,
\begin{equation}\label{eq:mseloss}
\displaystyle \operatorname {MSE} = \sum_{f} \frac{w_f}{n_f}\sum _{v=1}^{n_f}\left(Y^f_{v}-{\hat {Y}^f_{v}}\right)^{2}, \quad w_f = \frac{\max_{f'} \sigma_{f'}^2}{\sigma_f^2}
\end{equation}
where $n_f$ is the number of values in the embedding of FM $f$, so that every FM contributes its mean error independently of the size of its embedding, and $\sigma_f^2$ is the mean per-dimension variance of its embeddings on the training set. Each term then measures the fraction of the FM's variance that is not reconstructed, so no FM dominates the loss through the scale of its embeddings; $w_f$ is 1 for CROMA, 1.23 for Copernicus-FM, 1.51 for DOFA, 1.62 for Scale-MAE, and 4.77 for Prithvi-EO-2.0. In multi-teacher distillation, standardizing each teacher's features with a single scale in this way improves on the unweighted MSE \cite{ranzinger2024phis}, and Kendall et al.~\cite{kendall2018multitask} learn similar inverse-variance weights for the losses of multiple tasks.

In our challenge submission we instead hand-weighted the FMs' terms (by 1 for Copernicus-FM and DOFA, 0.5 for CROMA, 2 for Prithvi-EO-2.0, and 0.75 for Scale-MAE) based on their relative losses. We had to replace these weights after the fixes to the embedding generation (see \cref{sec:embedding_correction}). With the inverse-variance weights, the fusion of all five FMs performs on par with the hand-weighted one: a \meanq{} of $22.29 \pm 0.16$ against $22.09 \pm 0.17$.

\subsection{Correction of the Prithvi-EO-2.0 and Scale-MAE Embeddings}
\label{sec:embedding_correction}
In our challenge submission, the Prithvi-EO-2.0 and Scale-MAE embeddings were accidentally computed by randomly initialized networks. There was a mismatch between the network sizes and those of the downloaded checkpoints. The embedding scripts loaded the pretrained checkpoints non-strictly, none of the parameter names matched, and no error was raised. The Prithvi-EO-2.0 inputs were, in addition, shifted by one spectral band. We recomputed both embeddings with the correct weights: Prithvi-EO-2.0 with its 600M-parameter checkpoint, and Scale-MAE with its ViT-Large checkpoint.

All results in the following sections use the recomputed embeddings, with the architecture and training setup unchanged, except for the inverse-variance loss weights (\cref{eq:mseloss}).

\subsection{Evaluation Metrics}
\label{sec:metrics}

We evaluate our method using four metrics:
\begin{enumerate}[\itemsep=0.4em]
    \item The \textbf{mean quality score} provided \textbf{by NeuCo-Bench} for every model, calculated as
    \begin{equation}
        \overline{Q} = \avg_t\left(Q_t\right)~\text{with}~Q_t=100\epsilon\frac{\avg_k(s^k_t)}{\std_k(s^k_t) + \epsilon}
    \end{equation} where \(s^k_t\) is the score on task \(t\) when the linear probe is trained on data fold \(k\) of $K=40$, and $\epsilon=0.02$ for numerical stability. On each fold, NeuCo-Bench trains a linear probe, a single linear layer with PyTorch's default random initialization, with AdamW at a learning rate of $10^{-3}$ and a batch size of 64 for 20 epochs, on 90\% of the samples of the task; $s^k_t$ is the best score on the remaining 10\% among the 20 epochs. The embeddings are standardized with a scalar mean and standard deviation.
    \item We introduce \textbf{a task-normalized quality score},
    \begin{equation}
        Z_m = \avg_t\left(\frac{Q^m_t - \avg_m(Q^m_t)}{\std_m(Q^m_t)}\right)\quad
    \end{equation} This score is used to highlight the relative score differences between methods labeled by $m$, with each task $t$ given the same importance, as models tend to produce $Q_t$ values in a particular range for a given task $t$.
    \item The \textbf{reconstruction error}: the weighted MSE of \cref{eq:mseloss} on the validation set.
    \item The \textbf{coefficient of determination} (R-squared)
    \begin{equation}
        R_t^2 = 1 - \sum_i \left(y^t_i-\hat y^t_i\right)^2 \big/ \sum_i\left(y^t_i-\bar y^t\right)^2 
    \end{equation}
    where $\hat y^t_i$ is the prediction for embedding $i$ on downstream task $t$, and $y^t_i$ its ground truth. Negative $R^2$ values indicate model performance that is worse than simply predicting the mean $\bar y^t=\frac{1}{n}\sum_{i=1}^n y_i^t$.
\end{enumerate}

\section{Results and Discussion}

\subsection{Challenge and Benchmark Scores}

In the challenge rankings, our method achieved a top \meanq{} value of 15.23. It was calculated on \(K=200\) folds, and excluded the cloud and missing data prediction tasks. Retraining our method with the new embeddings and the inverse-variance loss weights achieves 16.70 on the challenge leaderboard, 1.47 above our original score.

To make future comparisons easier, the results reported below use the default configuration settings from the since-published NeuCo-Bench repository, which sets \(K=40\) and includes the two extra tasks on clouds and missing data. The two \texttt{noise} tasks are only useful as sanity checks, so we also exclude these from the reported \meanq{} values. These changes increase the measured \meanq{} from 16.70 to \(22.29 \pm 0.16\) for the fusion of all five FMs.

\subsection{Ablation Study}

\Cref{tab:ablation_results} lists the performance of the fused embeddings, together with the results of our ablation study. The individual geospatial FMs are evaluated separately, and fused progressively in the order of their single-model \meanq{}, both from best to worst and from worst to best. The best to worst ablation approximates a scenario where we know how well the FMs perform in general, but do not know the specific downstream tasks the compressed embeddings will be used for. The worst to best ablation approximates a worst-case scenario, where the individual FM performance is the exact opposite of what is required by the downstream tasks. Pr + Sc + Co + D is an additional row, with DOFA instead of CROMA as the fourth FM, to assess the surprising performance of CROMA on the \texttt{nodata} task. Detailed optimization of the combination of FMs, however, is out of scope for this work.
Results are averaged over 16 training runs with randomized seeds. 95\% confidence intervals ($CI_{95}$) are calculated using two-tailed $z$~intervals. Confidence intervals for \(\overline{R^2}\) are \(\leq 0.005\) and for \(Z_m\) are \(\leq 0.08\).

\begin{figure}[tb]
    \centering
    \includegraphics[width=\linewidth]{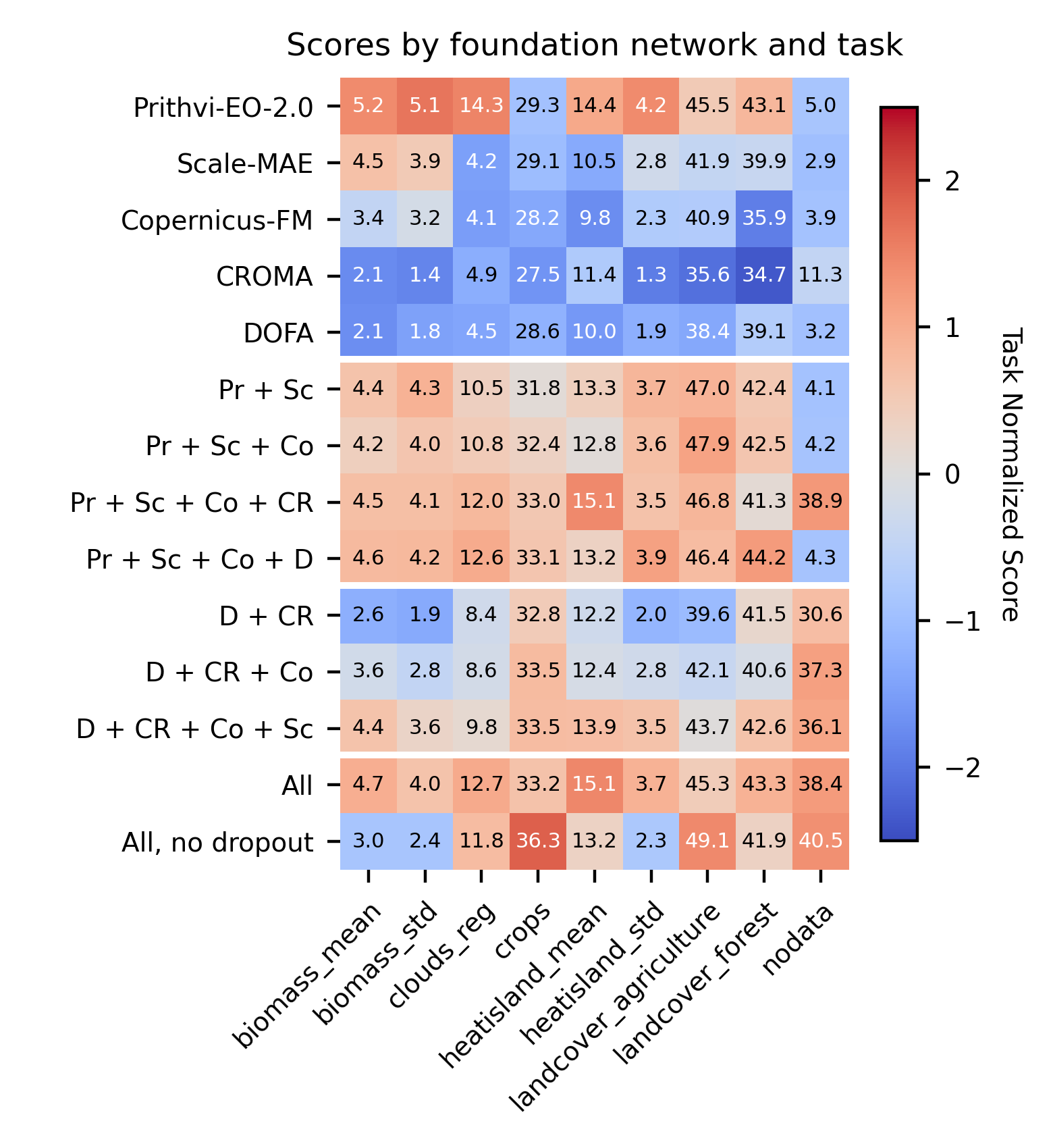}
    \caption{A per-task breakdown of the ablation study. Coloring is based on the task-normalized score \(Z_m\), while the numbers indicate the task-wise \(Q\) quality scores of NeuCo-Bench. D, CR, Co, Pr, and Sc abbreviate DOFA, CROMA, Copernicus-FM, Prithvi-EO-2.0, and Scale-MAE, respectively.}
    \label{fig:heatmap}
\end{figure}

\Cref{fig:heatmap} depicts a per-task breakdown of $Q$ scores for the ablation study, together with the relative $Z_m$ score (depicted by the color).
Fusion raises the per-task scores well above those of any single FM on two of the nine tasks, \texttt{crops} (up to 36.3 versus 29.3) and \texttt{nodata} (up to 40.5 versus 11.3), and slightly on the land cover tasks and \texttt{heatisland\_mean}. On the biomass, \texttt{clouds\_reg}, and \texttt{heatisland\_std} tasks, Prithvi-EO-2.0 alone remains the best. The fused embeddings, however, perform more evenly across the tasks than the individual FMs, whose performance fluctuates strongly, and this shows in their $Z_m$.

\begin{table}[t!]
    \centering
        \caption{Performance metrics for the ablation study, including FMs and their combinations. D, CR, Co, Pr, and Sc abbreviate DOFA, CROMA, Copernicus-FM, Prithvi-EO-2.0, and Scale-MAE, respectively.
        We report mean quality \meanq{} and mean coefficient of determination $\overline{R^2}$ over all tasks, task-normalized quality \(Z_m\), and the reconstruction error MSE (\cref{eq:mseloss}) on the validation set, divided by the number of fused FMs (N). The fusion rows add the FMs in the order of their single-model \meanq{}, starting from the best (Pr + Sc) or from the worst (D + CR). The last two rows are the fusion of all five FMs, with and without dropout. $Z_m$ is computed over all results of the ablation study, each row of the table constituting one $m$.}
    \begin{tabular}{@{}lcccc@{}}
        \toprule
        \multicolumn{1}{c}{Single Model} & \(\overline{Q} \pm \mathit{CI}_{95} \uparrow\) & \(\overline{R^2}\) $\uparrow$ & \(Z_m \uparrow\) & MSE/N \(\downarrow\) \\ \midrule
        Prithvi-EO-2.0 (Pr)  & $18.45 \pm 0.11$ & 0.52 & 0.73  & \textbf{0.004} \\
        Scale-MAE (Sc)       & $15.51 \pm 0.12$ & 0.45 & -0.52 & 0.006 \\
        Copernicus-FM (Co)   & $14.62 \pm 0.13$ & 0.44 & -1.05 & 0.010 \\
        CROMA (CR)           & $14.48 \pm 0.15$ & 0.45 & -1.56 & 0.005 \\
        DOFA (D)             & $14.40 \pm 0.12$ & 0.41 & -1.29 & 0.015 \\
        \midrule
        \multicolumn{1}{c}{Fusion Ablation} & \(\overline{Q} \pm \mathit{CI}_{95} \uparrow\)   & \(\overline{R^2}\) $\uparrow$ & \(Z_m \uparrow\) & MSE/N \(\downarrow\) \\ \midrule
        Pr + Sc           & $17.95 \pm 0.15$ & 0.50 & 0.42 & 0.007 \\
        Pr + Sc + Co      & $18.04 \pm 0.11$ & 0.50 & 0.38 & 0.011 \\
        Pr + Sc + Co + CR & $22.13 \pm 0.16$ & 0.58 & 0.79 & 0.012 \\
        Pr + Sc + Co + D  & $18.51 \pm 0.11$ & 0.52 & 0.64 & 0.016 \\ \midrule
        D + CR            & $19.07 \pm 0.14$ & 0.51 & -0.42 & 0.014 \\
        D + CR + Co       & $20.42 \pm 0.16$ & 0.54 & 0.02 & 0.017 \\
        D + CR + Co + Sc  & $21.24 \pm 0.16$ & 0.56 & 0.55 & 0.017 \\ \midrule
        All, no dropout   & $\mathbf{22.27} \pm 0.13$ & 0.57 & 0.40 & 0.010 \\
        All               & $\mathbf{22.29} \pm 0.16$ & \textbf{0.59} & \textbf{0.91} & 0.017 \\ \bottomrule
    \end{tabular}
    \label{tab:ablation_results}
\end{table}

Starting from the best single FM, fusion only pays off once CROMA is added (\cref{tab:ablation_results,fig:heatmap}).
Prithvi-EO-2.0 is by far the best single model (18.45), followed by Scale-MAE (15.51), while Copernicus-FM, CROMA, and DOFA all lie within 0.22 of each other. Adding Scale-MAE, Copernicus-FM, and DOFA to Prithvi-EO-2.0 leaves \meanq{} between 17.95 and 18.51. With CROMA instead of DOFA as the fourth FM, \meanq{} rises to 22.13, and the fusion of all five gives the best result in the table (22.29), just at the edge of the confidence interval of the four FMs with CROMA. The jump is almost entirely due to the \texttt{nodata} task: every fusion containing CROMA scores over 30 on it, every fusion without CROMA at most 4.3, and CROMA alone 11.3. Why CROMA only unlocks this task in combination with other FMs remains an open question.

The fusions that contain both Prithvi-EO-2.0 and CROMA also perform most evenly across the tasks. Among the fusions with dropout, these two score highest on \(\overline{R^2}\) (0.58 and 0.59, against 0.52 for Prithvi-EO-2.0 alone) and on \(Z_m\) (0.79 and 0.91, against 0.73), while the fusions without CROMA stay at or below Prithvi-EO-2.0 alone on both. This more even performance across the tasks, summarized by \(Z_m\), makes the fusion preferable to Prithvi-EO-2.0 alone.

When the FMs are fused in the opposite order, starting from the two weakest, \meanq{} rises with every added FM. DOFA and CROMA together already reach 19.07, above Prithvi-EO-2.0 alone, and adding Copernicus-FM, Scale-MAE, and finally Prithvi-EO-2.0 raises \meanq{} to 20.42, 21.24, and 22.29. Most of this again comes from \texttt{nodata}: averaged over the other eight tasks, the fusions without Prithvi-EO-2.0 reach 17.6, 18.3, and 19.4, below Prithvi-EO-2.0 alone (20.1), and only adding Prithvi-EO-2.0 brings them to its level (20.3). Still, D + CR already scores higher on these eight tasks than DOFA (15.8) or CROMA (14.9) alone, so the fusion of weak FMs adds information that none of them carries on its own. The challenge submission used all five FMs, since during the challenge the downstream tasks were unknown, and a broad, diverse set of FMs was the safer choice. According to the ablation results, no subset of the FMs does better a posteriori.

Per FM, the reconstruction error grows as more FMs share the embedding, from 0.004--0.015 for single FMs to 0.017 for all five, independently of \meanq{}. For example, D + CR + Co + Sc and Pr + Sc + Co + D have almost the same error (0.017 and 0.016), but differ by 2.7 in \meanq{}.

Dropout does not change \meanq{}. Without the dropout layers, the fusion of all five FMs reaches a \meanq{} of $22.27 \pm 0.13$, compared to $22.29 \pm 0.16$ with dropout (\cref{tab:ablation_results}), while $\overline{R^2}$ is slightly lower without dropout (0.57 against 0.59). Dropout does, however, shift the per-task scores (\cref{fig:heatmap}): without it, \texttt{crops}, \texttt{landcover\_agriculture}, and \texttt{nodata} score higher (36.3, 49.1, and 40.5 against 33.2, 45.3, and 38.4), and the biomass and heat island tasks lower (e.g.\ \texttt{biomass\_mean} 3.0 against 4.7, \texttt{heatisland\_mean} 13.2 against 15.1), which lowers $Z_m$ from 0.91 to 0.40. Dropout raises the reconstruction error, from 0.010 to 0.017, while \meanq{} stays the same, so here, too, the reconstruction error does not predict downstream performance well.

\subsection{Attribution of Predictions}
\label{sec:saliency}

\begin{figure}[tb]
    \centering
    \includegraphics[width=\linewidth]{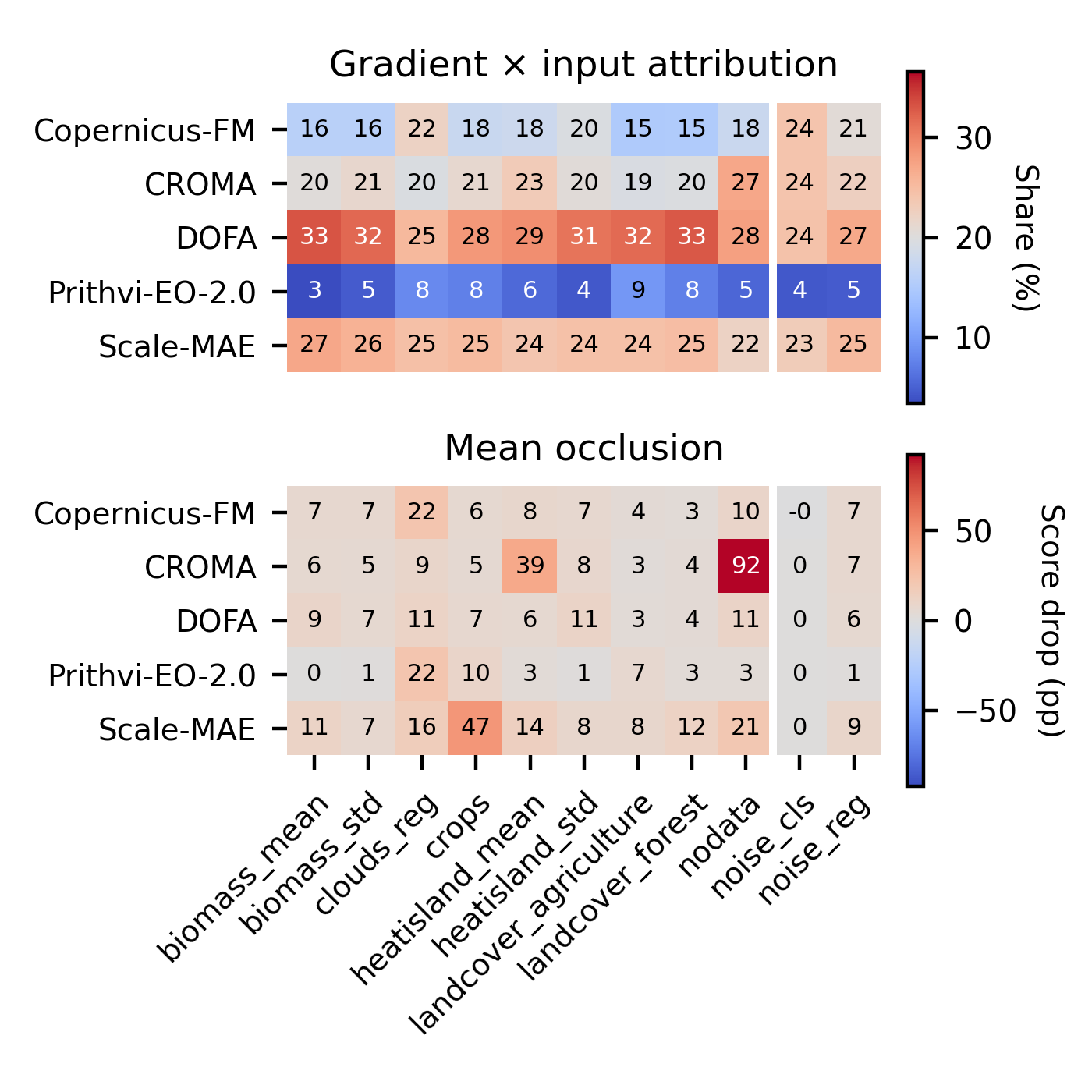}
    \caption{Attribution of the NeuCo-Bench probe predictions to the FM embeddings for the fusion of all five FMs, averaged over 16 training runs. Top: share of the total gradient $\times$ (input $-$ mean) attribution per FM, in \%. Equal attention to all input features would align the percentages with the relative sizes of the FM embeddings: 12.8\% for Copernicus-FM, 17.0\% for CROMA, 25.5\% for DOFA, 10.6\% for Prithvi-EO-2.0, and 34.0\% for Scale-MAE. Bottom: drop of the task score ($R^2$, or F1 for \texttt{noise\_cls}) in percentage points when one FM's embedding is replaced by its mean. The last two tasks, \texttt{noise\_cls} and \texttt{noise\_reg}, are independent of the data and serve as a null reference (see \cref{sec:noise_tasks}).}
    \label{fig:attribution}
\end{figure}

\begin{figure}[tb]
    \centering
    \includegraphics[width=\linewidth]{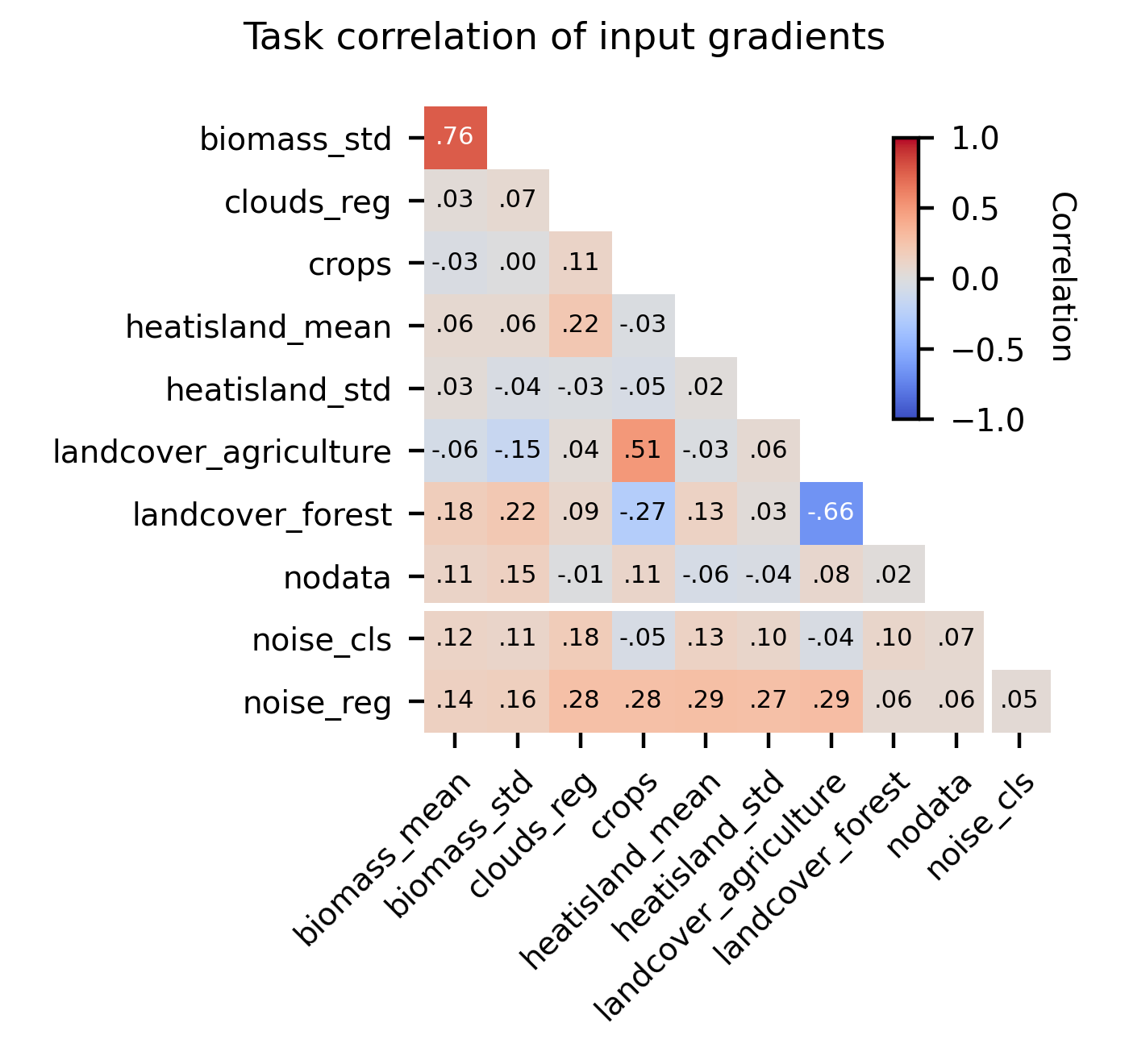}
    \caption{Pearson correlation of the mean input gradients of the probes between tasks, with each input scaled by its standard deviation. High correlation (or anti-correlation) values suggest that the same input features are used to solve the respective tasks.}
    \label{fig:task_correlation}
\end{figure}

To see which FM embeddings the downstream predictions rely on, we attribute the predictions of the NeuCo-Bench linear probes back to the concatenated FM embeddings at the input of our encoder (\cref{fig:attribution}, top). For every trained encoder and task, we average the probes of all $K=40$ folds (which for linear probes is equivalent to their ensemble) and compute the gradient of the probe output with respect to the FM embeddings, through the probe, the standardization of NeuCo-Bench, and our encoder. Following the gradient-based explanations of Baehrens et al.~\cite{baehrens2009explainindividualclassificationdecisions} and the reference input of DeepLIFT~\cite{shrikumar2019learningimportantfeaturespropagating}, we multiply the gradient by the difference between the input and the mean input of the dataset, and sum the absolute attributions per FM. All attributions are computed on the labeled samples of each task. As a second, more direct measure, we calculate mean occlusion \cite{zeiler2014visualizing}: we replace the embedding of one FM by its mean over the dataset, and record the drop in the task score (\cref{fig:attribution}, bottom).

Since the NeuCo-Bench probes were trained on most of these samples, we include the \texttt{noise\_reg} task as a null reference \cite{adebayo2018sanity}: its in-sample score ($R^2 = 0.11$) and score drops show the level that probe overfitting alone produces. For \texttt{noise\_cls}, occluding any FM changes it by less than one point, so it gives no reference for score drops.

The gradient attribution mostly reflects the variance in each FM's embeddings. It is distributed across the FMs in almost the same way for every task, including the noise tasks, and close to each FM's share of the total variance of the encoder input: about 31\% for Scale-MAE, and only 3\% for Prithvi-EO-2.0, whose embedding has the fewest values and the lowest variance. We would expect the loss weights $w_f$ in \cref{eq:mseloss} to partially correct for this, and the gradient attributed to the noise tasks is indeed larger for Prithvi-EO-2.0 and smaller for Scale-MAE than the variance alone would suggest, but the effect remains small. The attributions are stable across probes, as those computed from the even and the odd folds correlate with $r \geq 0.93$ for every task, but equally so for the noise tasks, so stability alone does not make an attribution meaningful~\cite{sujatha2023empirical}.

Occlusion separates the FMs more clearly. Since the probes were fit on these samples, occluding an FM lowers the in-sample $R^2$ even on \texttt{noise\_reg}: by 6 to 9 percentage points for four of the FMs, but by only 1 point for Prithvi-EO-2.0. This noise level follows the input variance as well, because replacing a low-variance embedding by its mean changes the encoder input the least. We therefore compare every score drop with the noise level of the occluded FM. Measured this way, Prithvi-EO-2.0 is the FM the probes use most consistently: occluding it costs more than twice its noise level on six of the nine tasks, although its absolute drops are small on all tasks except \texttt{clouds\_reg}.

The FMs that a task relies on agree with the single-model results (\cref{fig:heatmap}). \texttt{nodata} relies almost entirely on CROMA, the only FM that scores well on it alone, and \texttt{clouds\_reg} relies most on Prithvi-EO-2.0, the best single model on it by far. On \texttt{crops}, the land cover tasks, and \texttt{heatisland\_mean}, where several FMs score similarly alone, the probes rely on the best one or two of them: Prithvi-EO-2.0 and Scale-MAE for \texttt{crops}, Prithvi-EO-2.0 for land cover, and CROMA and Prithvi-EO-2.0 for \texttt{heatisland\_mean}. On the two biomass tasks and \texttt{heatisland\_std}, no FM exceeds 1.83 times its noise level. On these three tasks, all embeddings score lowest, and the fusion scores below Prithvi-EO-2.0 alone, which suggests that the probes do not fully exploit, or have access to, the information that makes Prithvi-EO-2.0 the best single model there.

Comparing occlusion with the ablation study (\cref{fig:heatmap}) shows where an FM's information is unique. CROMA is the only FM that solves \texttt{nodata} in both evaluations. Likewise, Prithvi-EO-2.0 gives the largest occlusion drop on \texttt{clouds\_reg}, which is also the task that gains most when it is added to the other four FMs (from 9.8 to 12.7). Scale-MAE shows the opposite case. Occluding it costs 47 points on \texttt{crops}, yet adding it to D + CR + Co does not change the score. The probes seem to use Scale-MAE when it is available, but the other FMs carry the same information. The same holds for Prithvi-EO-2.0 on most tasks, as the four other FMs together come close to the fusion of all five.

To compare which input features the tasks use, we take the signed mean gradient of each probe. The gradient points in the direction of the input space that the task uses, and can be compared between tasks. For every task $t$, we compute $\mathbf{g}_t = \frac{1}{|\mathcal{S}_t|}\sum_{i \in \mathcal{S}_t} \nabla_{\mathbf{x}} p_t(\mathbf{x}_i)$, where $p_t$ is the mean probe of the $K$ folds applied to the standardized output of our encoder, $\mathbf{x}$ the concatenated FM embeddings, and $\mathcal{S}_t$ the labeled samples of the task. Since the FM embedding values have different scales, we multiply the gradient of each input dimension $j$ by its standard deviation $s_j$ over the dataset, $u_{t,j} = s_j\, g_{t,j}$, and compute the Pearson correlation $r_{t,t'}$ of $\mathbf{u}_t$ and $\mathbf{u}_{t'}$ over all $D = 24{,}064$ input dimensions, averaged over the 16 training runs.

\Cref{fig:task_correlation} compares the tasks with each other. The gradients of \texttt{noise\_reg}, whose labels are independent of the data, correlate with those of the real tasks by up to $r = 0.29$, which sets a baseline level for chance correlations. Most pairs of real tasks stay below this level, except for those whose labels are correlated: \texttt{biomass\_mean} and \texttt{biomass\_std} ($r = 0.76$, while their labels correlate at 0.83) and \texttt{landcover\_agriculture} and \texttt{landcover\_forest} ($r = -0.66$, labels $-0.76$). \texttt{crops} and \texttt{landcover\_agriculture}, which are both impacted by agricultural land use, are labeled on completely disjoint samples, but their gradients recover an expected correlation.

\subsection{Reconstruction Error and Downstream Performance}

\label{sec:training_dynamics}
\begin{figure}[tb]
    \centering
    \includegraphics[width=\linewidth]{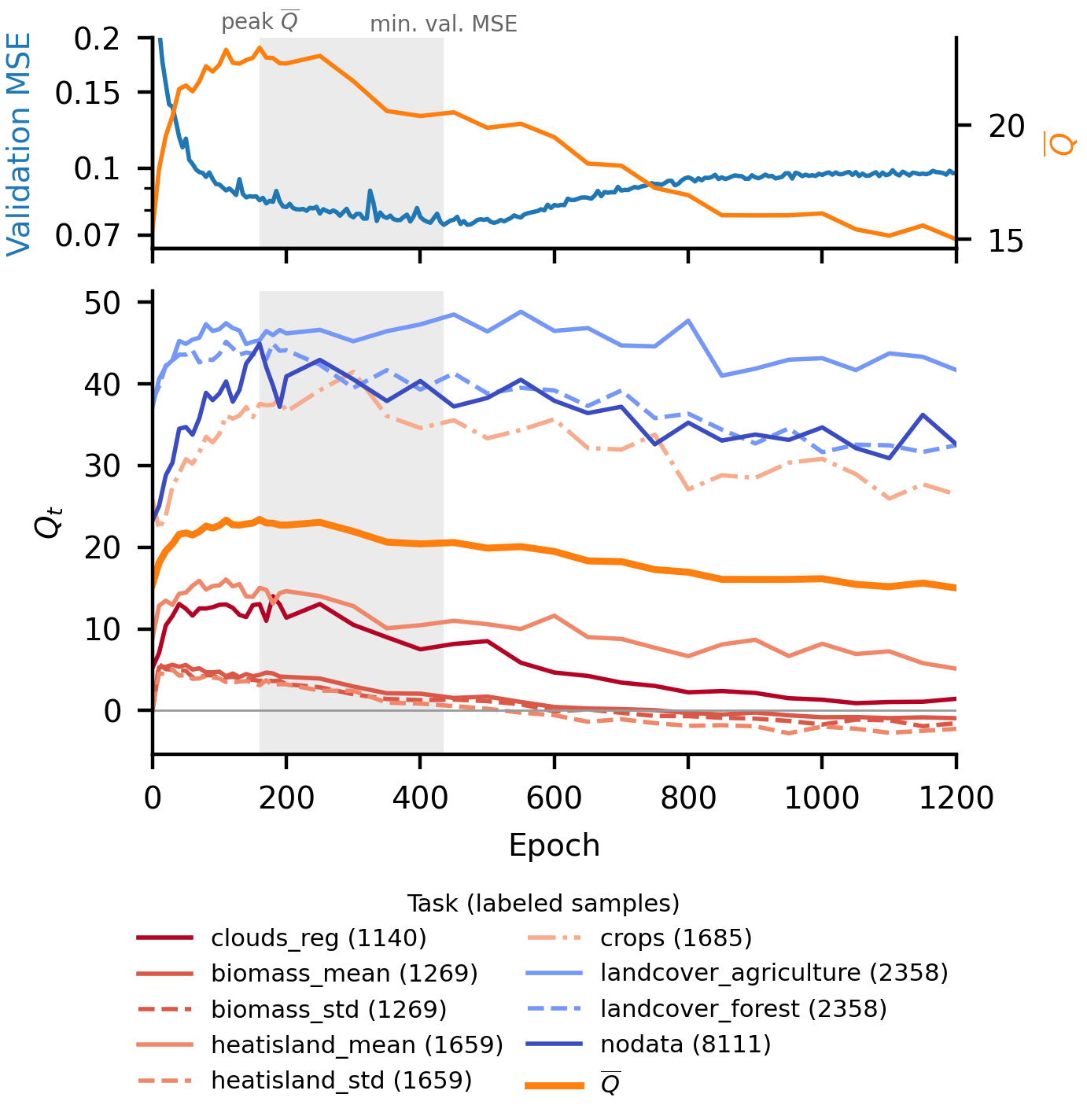}
    \caption{A single run of all five FMs, trained with a constant learning rate for 1200 epochs instead of 160. Top: validation MSE (blue) and \meanq{} (orange). Bottom: per-task $Q_t$ and \meanq{}; tasks are colored by their number of labeled samples. The gray band marks the epochs of interest between the highest \meanq{} (epoch 160) and the lowest validation MSE (epoch 435).}
    \label{fig:training_dynamics}
\end{figure}

In the early stages of the challenge, we observed that prolonged training degraded our results, \textit{even when} our validation set showed a lower reconstruction error. In this section we explore the training dynamics of the autoencoder to understand why its reconstruction error does not necessarily predict downstream performance.

\Cref{fig:training_dynamics} shows the dynamics for a single run, trained for 1200 epochs with a fixed learning rate. \meanq{} peaks at 23.40 at epoch 160, and falls to 20.57 by epoch 450 and to 15.01 by epoch 1200. The validation MSE, in contrast, keeps decreasing until epoch 435. Beyond this point, the autoencoder overfits its training set, and a decline of \meanq{} is to be expected. We focus on the epochs between 160 and 435, in which embedding reconstruction improves while \meanq{} decreases. Checkpoints were saved every 50 epochs, so the following analyses compare epoch 150, the last checkpoint before the peak of \meanq{}, with epoch 450, the first checkpoint after the minimum of the validation MSE.

The dynamics differ between the downstream tasks (\cref{fig:training_dynamics}, bottom). From epoch 150 to 450, $R^2$ falls by 0.08 to 0.17 for \texttt{clouds\_reg} and the biomass and heat island tasks (the tasks with the fewest labeled samples), and by less than 0.02 for the others.

\begin{figure}[tb]
    \centering
    \includegraphics[width=\linewidth]{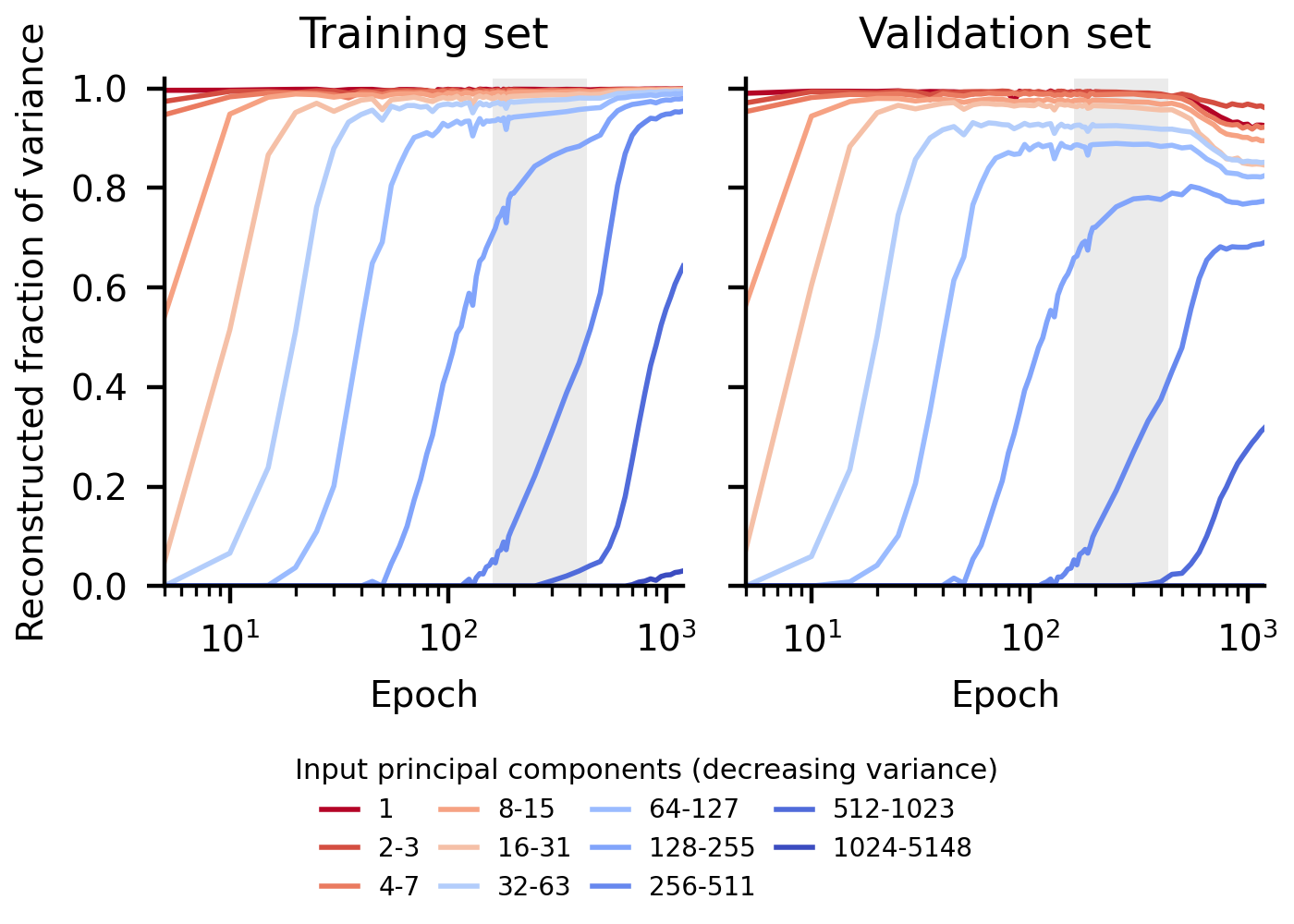}
    \caption{Fraction of the variance along the principal components of the concatenated FM embeddings that the autoencoder reconstructs, on the training (left) and validation set (right), for bins of components ordered by decreasing variance. The principal components are computed on the training set, in the metric of the MSE loss (\cref{eq:mseloss}). The gray band corresponds to the epochs of interest, as in \cref{fig:training_dynamics}.}
    \label{fig:pc_learning}
\end{figure}

To get a clearer picture of what the autoencoder learns in this period, we project its reconstruction error onto the principal components of its input (\cref{fig:pc_learning}). The components are learned strictly in the order of their variance: components 1 to 7 are reconstructed within 5 epochs, components 64 to 127 within about 60, and the number of learned components roughly doubles whenever the training time doubles. This is consistent with the behavior that Balestriero and LeCun~\cite{balestriero2024learningreconstructionproducesuninformative} describe, and from this they argue that reconstruction learns the low-variance features useful for perception last.

Between epochs 150 and 450, our autoencoder learns components 256 to 511, whose reconstructed fraction on the validation set rises from 0.05 to 0.43, so the validation MSE keeps falling. By the argument of Balestriero and LeCun, these low-variance components are useful for perception, so learning them should increase \meanq{}, since the embeddings gain information about their inputs. To understand why \meanq{} decreases, we turn to the details of linear probing in NeuCo-Bench.

\begin{figure}[tb]
    \centering
    \includegraphics[width=\linewidth]{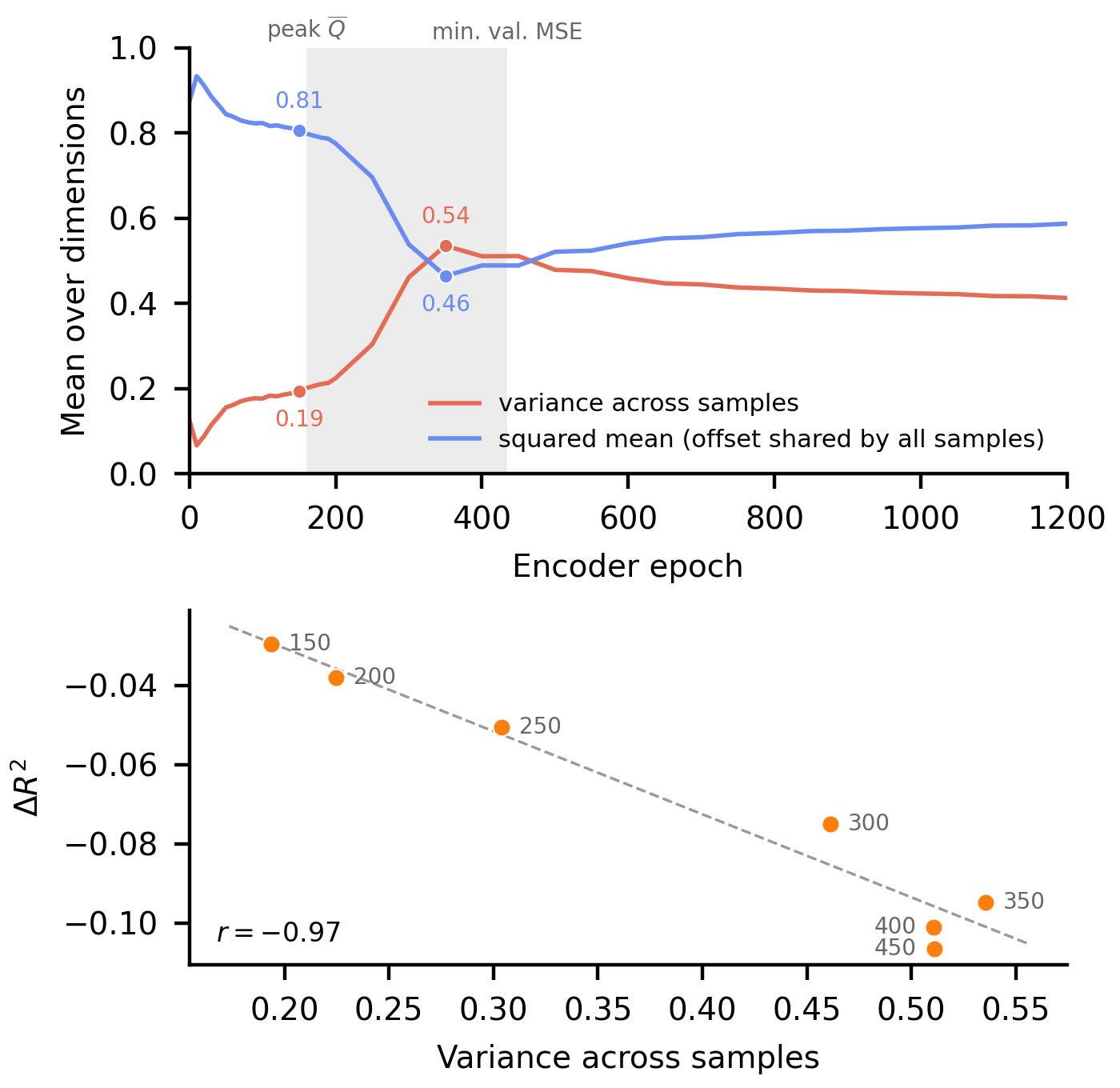}
    \caption{The standardized embeddings of the run in \cref{fig:training_dynamics}. Top: the variance across samples and the squared mean, an offset shared by all samples, both averaged over the embedding dimensions. NeuCo-Bench's standardization with a single mean and standard deviation makes the two add up to one. Bottom: $R^2$ lost by the randomly initialized probe relative to the probe trained from zero weights, averaged over the tasks, against the mean variance across samples, for the checkpoints of epochs 150 to 450. Gray band as in \cref{fig:training_dynamics}.}
    \label{fig:embedding_variance}
\end{figure}

\begin{figure}[tb]
    \centering
    \includegraphics[width=\linewidth]{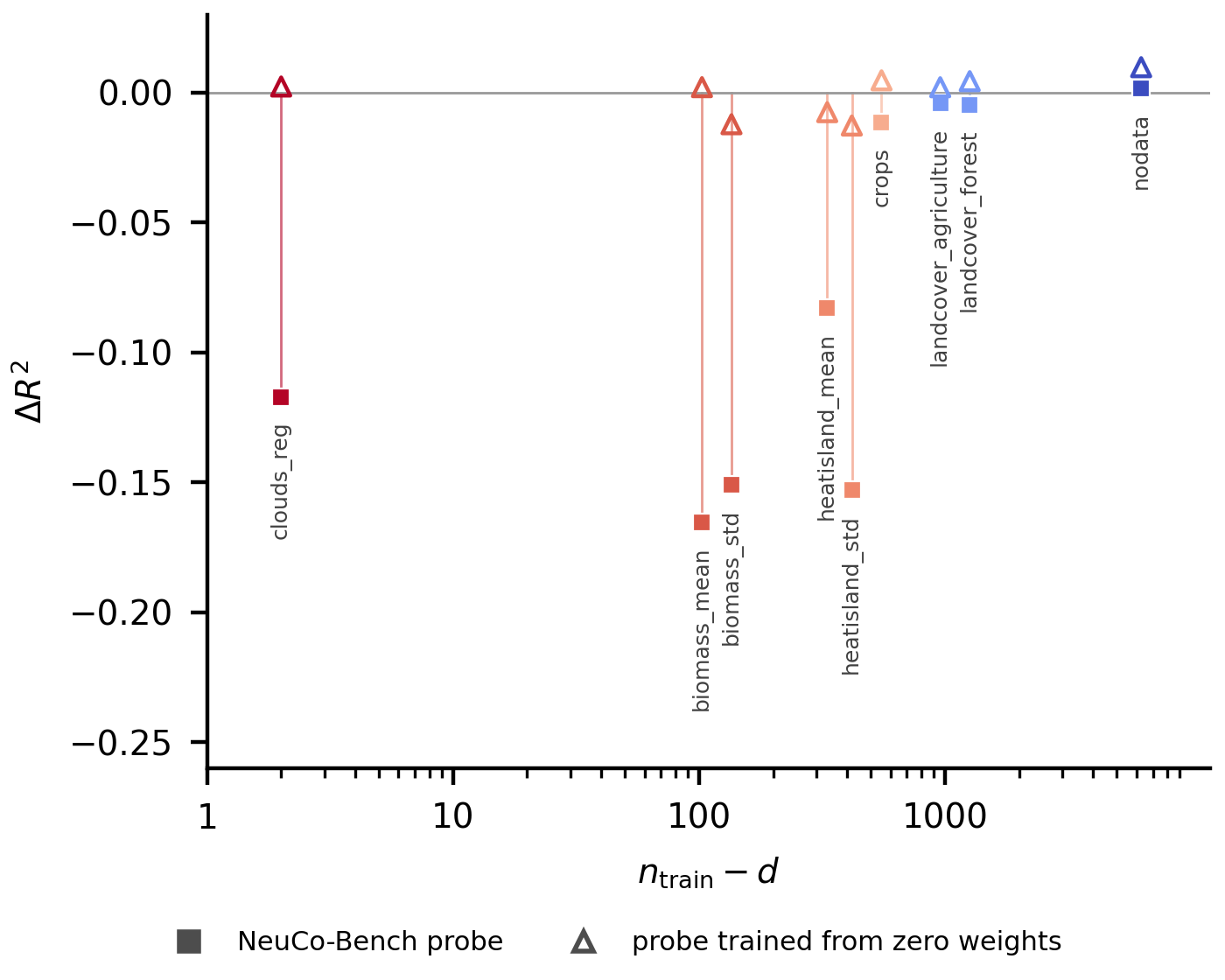}
    \caption{Change of $R^2$ per task between epochs 150 and 450, against the number of training samples per fold ($n_{\text{train}}$) minus the embedding dimension ($d = 1024$). Squares: default NeuCo-Bench probe; triangles: the same probe initialized with zero weights. Tasks that share $n_{\text{train}}$ are shifted apart horizontally for clarity, but marked with the same color.}
    \label{fig:delta_r2}
\end{figure}

The NeuCo-Bench probe is a linear layer with random initialization (\cref{sec:metrics}). At initialization it makes random predictions with variance proportional to the variance of the standardized embeddings across samples. This variance changes during training: between epochs 150 and 350, the encoder converts part of a mean offset shared by all embeddings into differences between samples, and the variance across samples nearly triples, from 0.19 to 0.54 of the total (\cref{fig:embedding_variance}, top). Across the seven checkpoints between epochs 150 and 450, the change in $R^2$ from zero-weight to random initialization of the linear probe is strongly anti-correlated with the variance of the embeddings across samples ($r = -0.97$, \cref{fig:embedding_variance}, bottom). Training the same probe from zero weights removes the decline, as shown in \cref{fig:delta_r2}.

We may peak into why this happens if we explore the dynamics governing a linear probe trained with minibatch SGD following Jain et al.~\cite{jain2018parallelizing} and Advani et al.~\cite{advani2020high}. A linear probe with weights $w\in\mathbb{R}^{d}$ is trained under MSE loss with minibatch SGD from initial weights $w_0$. After $t$ steps, the weights reach~\cite[Eqs.~(12), (14)--(15)]{jain2018parallelizing} \[w_t=w_t^{(0)}+Q_tw_0,\] where $w_t^{(0)}$ are the weights reached from $w_0=0$ on the same minibatches, and $Q_t$ is a product of $t$ matrices, one per minibatch, that does not depend on $w_0$.

For a test sample $(\tilde x,\tilde y)$ with $\Sigma=\mathbb{E}[\tilde x\tilde x^\top]$, and $w_0$ randomly initialized independently of the data with zero mean and covariance $\sigma^2_0 I$, as in common default initializations, expanding the expected test error \[R(t)=\mathbb{E}[(\tilde y-\tilde x^\top w_t)^2]\] gives
\begin{equation}
  \begin{aligned}
    R(t)&=R_{\mathrm{zero}}(t)+P(t),\\
    P(t)&=\sigma_0^2\,\mathbb{E}\big[\operatorname{tr}\big(Q_t^\top\Sigma\,Q_t\big)\big]\;\ge\;0 ,
  \end{aligned}
  \label{eq:penalty}
\end{equation}
where $R_{\mathrm{zero}}(t)$ is the expected test error of the zero-initialized probe. At every step, the randomly initialized probe thus has a larger expected test error, by a penalty $P(t)$ that grows with $\sigma_0^2$ and with the scale of the embeddings through $\Sigma$. If the minibatches are drawn independently, $\mathbb{E}[Q_tQ_t^\top]$ decomposes into a full-batch gradient-descent step plus a positive semi-definite minibatch-noise term~\cite[after Eq.~(26)]{jain2018parallelizing}, so that
\begin{equation}
  P(t)\;\ge\;\sigma_0^2\sum_{i=1}^{d}(1-\eta\lambda_i)^{2t}\,u_i^\top\Sigma\,u_i ,
  \label{eq:decay}
\end{equation}
where $\eta$ is the learning rate, and $\lambda_i$ and $u_i$ are the eigenvalues and orthonormal eigenvectors of $\hat{\Sigma}=\frac{1}{n}\sum_{\mu=1}^{n}x_\mu x_\mu^\top$, the second-moment matrix of the $n$ training embeddings $x_\mu$. The initialization thus decays slowly along eigenvectors with small $\lambda_i$, and minibatch noise can only slow it further.

When $n$ is close to $d$, $\hat{\Sigma}$ has many eigenvalues close to zero, and early stopping cannot remove the initialization before the noise in the labels is fitted~\cite[Sec.~2.5]{advani2020high}. For simplicity, the derivation assumes plain minibatch SGD without weight decay, whereas the NeuCo-Bench probe is trained with AdamW and a weight decay of 0.01. Our empirical results below are nevertheless consistent with this analysis.

\begin{figure}[tb]
    \centering
    \includegraphics[width=\linewidth]{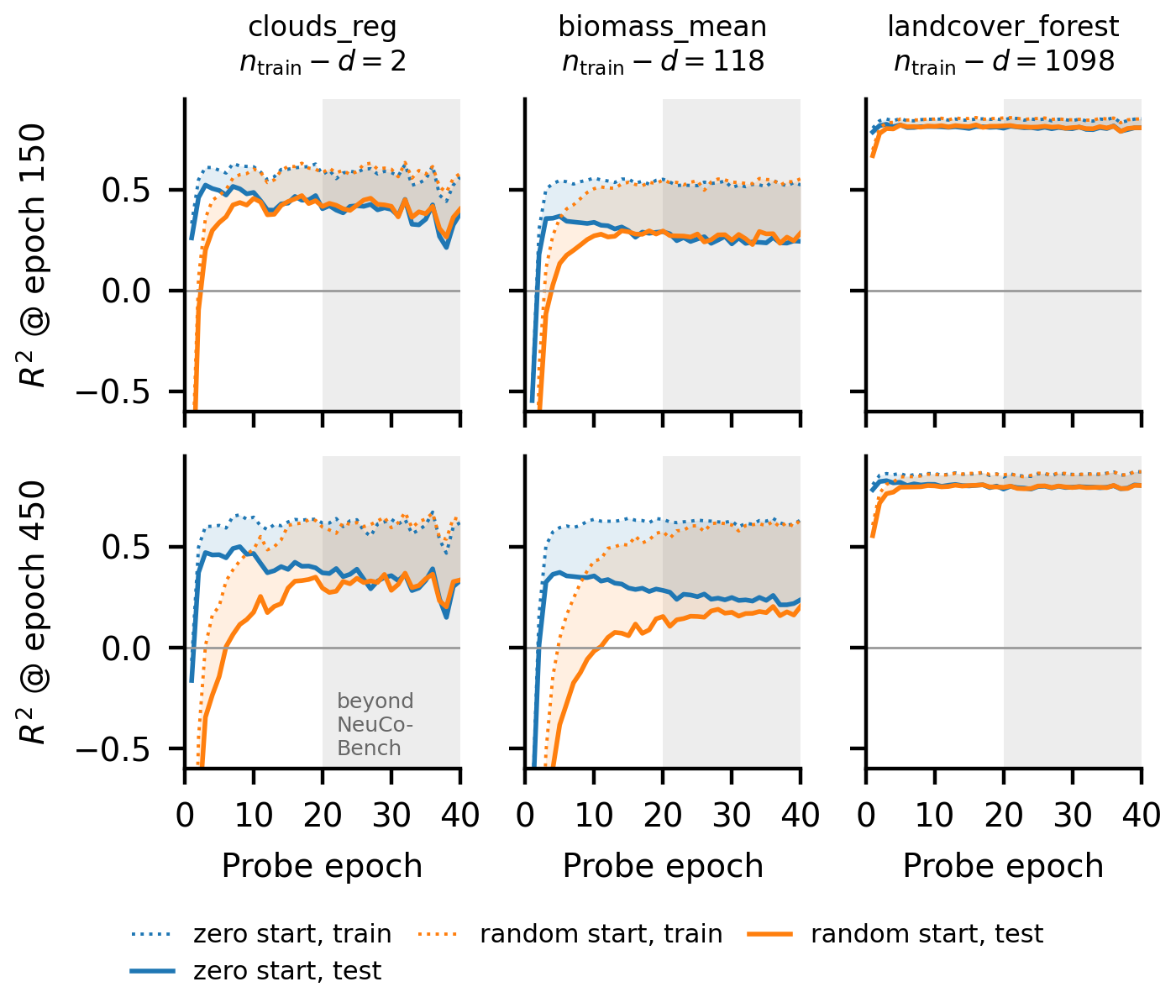}
    \caption{Inside the NeuCo-Bench probe, averaged over the 40 folds: train (dotted) and test (solid) $R^2$ per probe epoch, for the probe trained from PyTorch's default random initialization and from zero weights, on the embeddings produced by epochs 150 (top) and 450 (bottom). \texttt{clouds\_reg} and \texttt{biomass\_mean} are the two tasks with the fewest samples; \texttt{landcover\_forest} is presented as a control. NeuCo-Bench trains for 20 epochs; the shaded area shows our extension to better illustrate the dynamics.}
    \label{fig:probe_dynamics}
\end{figure}

\Cref{fig:probe_dynamics} shows that the randomly initialized probe cannot remove the penalty $P(t)$ in time. From zero weights, the probe overfits the small tasks within a few epochs. Its test $R^2$ peaks after 3 to 8 epochs, at about 0.37 for \texttt{biomass\_mean}, and then falls while the train $R^2$ stays around 0.6. The randomly initialized probe must, in addition, reduce the penalty $P(t)$. On the embeddings of epoch 150 it nearly does so in time: after five probe epochs, its random initialization adds an error of 0.28 times the label variance to the test predictions, and its best test $R^2$ in 20 epochs is 0.30. On the embeddings of epoch 450, the added error after five epochs is still 0.81, and by the time it has decayed, the probe has overfit, so its best test $R^2$ is only 0.15. Training the probe longer does not help, since overfitting continues while the random initialization decays. The effect is very similar on \texttt{clouds\_reg}. On \texttt{landcover\_forest}, which has 1,098 more training samples per fold than embedding dimensions, the train-test gap is small, and both probes reach a test $R^2$ of about 0.82 within 3 epochs on both checkpoints.

How fast a linear probe overfits depends on how many training samples it has per embedding dimension. For least squares with $n$ samples and $d$ Gaussian features, the expected excess test error is $\sigma^2 d / (n - d - 1)$, where $\sigma^2$ is the residual variance of the best linear predictor of the labels, and it diverges as $n$ approaches $d$~\cite{breiman1983many,hastie2022surprises}. The NeuCo-Bench probe is only weakly regularized, and with 10\% of the samples held out, the smallest tasks have only slightly more training samples per fold than the 1024 dimensions of the embeddings: 2 more for \texttt{clouds\_reg}, 118 for the biomass tasks, and 469 for the heat island tasks. 

\Cref{fig:delta_r2} plots the change in $R^2$ from encoder epoch 150 to 450 for each task against $n_{\text{train}} - d$. The decrease is confined to the tasks with $n_{\text{train}} - d$ below 500. Among these, \texttt{crops} decreases least, because its labels are predicted much better: relative to the label variance, $\sigma^2$ can be estimated as $1 - R^2$~\cite{breiman1983many}, and at epoch 150, $R^2$ is 0.82 for \texttt{crops}, against 0.58 and 0.18 for \texttt{heatisland\_mean} and \texttt{heatisland\_std}, at nearly the same $n_{\text{train}} - d$. When training the probes from zero weights, no task declines by more than 0.013.

\section{Conclusion}
Our method of fusing embeddings of geospatial FMs achieves the highest \meanq{} on the Embed2Scale challenge leaderboard (\cref{tab:challenge_results}). Under the default NeuCo-Bench configuration used in this paper, whose scores are not comparable with those of the leaderboard, this corresponds to a \meanq{} of 22.29 and a mean $R^2$ of 0.59 for the fusion of all five FMs.

Our analyses answer the three questions of the introduction.
First, the fusion of all five FMs beats each individual FM: the ablation shows a clear gap in \meanq{} between our fused embedding and the individual embeddings of geospatial FMs before fusion. The largest part of this gap comes from the \texttt{nodata} task, but fusion also helps without it and without the strongest FM: on the other eight tasks, the fusion of the four weaker FMs reaches 19.4, surpassing the best of them alone, and the fusion of all five matches Prithvi-EO-2.0 alone (20.3 against 20.1). When neither the downstream tasks nor the relative performance of the FMs is known a priori, fusing diverse FMs is, therefore, a robust strategy.

Second, the probes do not use the fused FMs evenly: our a posteriori attribution analysis shows that the probes recover and rely on information from different FMs for different tasks, for example on CROMA for \texttt{nodata} and on Scale-MAE for \texttt{crops}.

Third, the NeuCo-Bench score \meanq{} of an embedding depends not only on the information it retains, but also on how easily the linear probe can use it. With longer training, the reconstruction improves, and \meanq{} remains stable when the probe is initialized with zero weights, but falls when it is randomly initialized. The effect is strongest for tasks whose number of labeled samples is close to the number of probe weights. For such tasks, we recommend zero-initialized and regularized probes as the default.

Our results have the following limitations: they rest on one benchmark, one embedding size, and linear probes. The FMs receive different inputs (only CROMA is given Sentinel-2 L2A bands), so we cannot separate an FM's contribution from that of its data. Additionally, scores on the small tasks depend on the probe's random initialization.

In the future, including the latest EO FMs in our fusion approach and monitoring its performance on an updated NeuCo-Bench could provide a tool for tracking the progress of geospatial FMs.

\section*{Code and Data Availability}
Code is available at \url{https://github.com/KerekesDavid/embed2scale-solution} with the downstream tasks published at \url{https://huggingface.co/datasets/embed2scale/SSL4EO-S12-downstream}. The Embed2Scale data challenge, held at the 2025 CVPR EarthVision workshop, hosts its leaderboard at \url{https://eval.ai/web/challenges/challenge-page/2465} with additional details available at \url{https://github.com/DLR-MF-DAS/embed2scale-challenge-supplement}.

\section*{Acknowledgements}
This research is part of the EO-AI4GlobalChange project funded by Digital Futures, Stockholm, Sweden. This work was also funded by Embed2Scale, which is co-funded by the EU Horizon Europe program under Grant Agreement No.\ \texttt{101131841}. Additional funding for this project has been provided by the Swiss State Secretariat for Education, Research and Innovation (SERI) and UK Research and Innovation (UKRI). CMA acknowledges Columbia University's support and hospitality throughout 2025 and 2026.

\bibliographystyle{IEEEtran}
\bibliography{references}

\vfill

\end{document}